\documentclass[10pt,twocolumn,letterpaper]{article}

\usepackage[pagenumbers]{cvpr} % To force page numbers, e.g. for an arXiv version

\usepackage{graphicx}
\usepackage{amsmath}
\usepackage{amssymb}
\usepackage{booktabs}
\usepackage{multirow}
\usepackage{xspace}
\usepackage{xcolor}
\usepackage{colortbl}
\usepackage{tabularx}
\newcolumntype{Y}{>{\raggedleft\arraybackslash}X}
\usepackage{pifont}
\usepackage{tikz}
\usetikzlibrary{arrows.meta,positioning,calc,fit,backgrounds}

\definecolor{FillBlue}{HTML}{D9E7FA}
\definecolor{FillLavender}{HTML}{E9E4F6}  % harness and knowledge across tasks
\definecolor{FillGreen}{HTML}{E1F6CD}
\definecolor{PanelGray}{HTML}{F2F2F2}
\definecolor{StrokeBlue}{HTML}{7091C0}
\definecolor{StrokeGreen}{HTML}{88B763}
\definecolor{StrokeLavender}{HTML}{8C7DBE}
\definecolor{StrokeGray}{HTML}{818789}
\definecolor{Ink}{HTML}{2B2B2B}
\definecolor{Ours}{HTML}{4C72B0}
\definecolor{OursRow}{HTML}{EAF0F8}
\definecolor{realc}{HTML}{5F93C5}   % real scene
\definecolor{simc}{HTML}{5E8C3A}    % the agent's own world (text and arrows)
\definecolor{rsic}{HTML}{5E4F96}    % knowledge across tasks

\tikzset{
  module/.style   = {draw=StrokeBlue, fill=FillBlue, rounded corners=3pt, line width=0.6pt, inner sep=3pt,
                     align=center, font=\scriptsize, text=Ink},
  simnode/.style  = {module, draw=StrokeGreen, fill=FillGreen},
  datanode/.style = {module, draw=StrokeLavender, fill=FillLavender},
  flow/.style     = {-{Stealth[length=1.8mm]}, line width=0.7pt, draw=Ink},
  group/.style    = {draw=StrokeGray, dashed, rounded corners=4pt, inner sep=5pt},
  step/.style     = {circle, fill=Ink, text=white, font=\tiny\bfseries, inner sep=0.6pt, minimum size=3.2mm},
}

\newcommand{\cmark}{\ding{51}}
\newcommand{\xmark}{\ding{55}}
\newcommand{\best}[1]{\textbf{#1}}
\newcommand{\second}[1]{\underline{#1}}
\newcommand{\oursrow}{\rowcolor{OursRow}}

\newif\ifarxiv \arxivfalse
\newcommand{\ours}{WorldRSI\xspace}
\newcommand{\oursmeta}{WorldRSI-Meta\xspace}
\newcommand{\ourscont}{WorldRSI-Continuous\xspace}
\newcommand{\oursinitial}{W}           % its column in the Franka table of the appendix
\newcommand{\robotagent}{robot agent}  % arXiv: robot-use agent
\newcommand{\figdir}{figures_submission}   % main.tex uses figures_submission/, main_archive.tex uses figures/

\arxivtrue
\renewcommand{\ours}{\mbox{RUA-RSI}\xspace}  % \mbox: no line break inside the name
\renewcommand{\oursmeta}{\mbox{RUA-RSI}-Meta\xspace}
\renewcommand{\ourscont}{\mbox{RUA-RSI}-Continuous\xspace}
\renewcommand{\oursinitial}{R}
\renewcommand{\robotagent}{robot-use agent}
\renewcommand{\figdir}{figures}

\definecolor{cvprblue}{rgb}{0.21,0.49,0.74}
\usepackage[pagebackref,breaklinks,colorlinks,allcolors=cvprblue]{hyperref}
\hypersetup{
  pdftitle={RUA-RSI: Robot-Use Agents That Build Worlds to Recursively Improve Themselves},
  pdfauthor={Yunbei Zhang, Janet Wang, Yue Yang, Peilin Meng, Yunhao Luo, Jihun Hamm, Nuno Vasconcelos, Yijiang Li}}

\def\confName{CVPR}
\def\confYear{2027}

\title{\vspace{-31pt}RUA-RSI: Robot-Use Agents That Build Worlds\\to Recursively Improve Themselves\vspace{-8pt}}

\author{
\begin{tabular}[t]{@{}l@{\hspace{1.5em}}l@{\hspace{1.5em}}l@{\hspace{1.5em}}l@{}}
Yunbei Zhang$^{1*\dagger}$ & Janet Wang$^{1*}$ & Yue Yang$^{2}$ & Peilin Meng$^{3}$\\
Yunhao Luo$^{3}$ & Jihun Hamm$^{1}$ & Nuno Vasconcelos$^{4}$ & Yijiang Li$^{4\dagger}$
\end{tabular}\\
\noalign{\vskip 4pt}
$^{1}$Tulane\qquad $^{2}$UNC\qquad $^{3}$UMich\qquad $^{4}$UCSD\\[2pt]
{\normalsize $^{*}$Equal contribution\qquad $^{\dagger}$Co-corresponding authors}\\[6pt]
\textbf{Project page: \href{https://RUA-RSI.github.io}{RUA-RSI.github.io}}
}

\begin{document}

\twocolumn[{%
\renewcommand\twocolumn[1][]{#1}%
\maketitle
\begin{center}
\vspace{-1.3em}
\includegraphics[width=\textwidth]{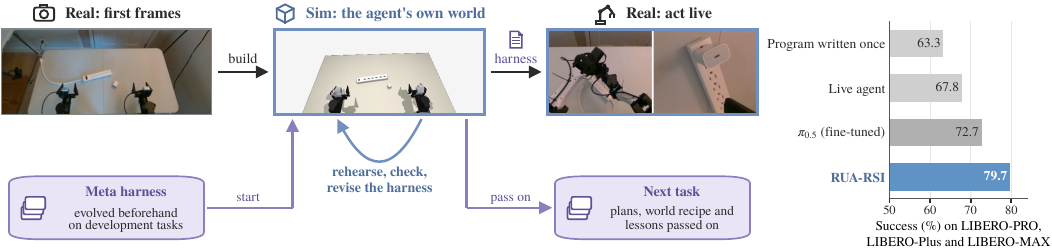}
\vspace{-1.5em}
\captionof{figure}{\textbf{\ours rehearses a new task in a world it builds itself, then acts.} Shown on the physical
robot plugging in a charger. From the first real frames the agent builds its own world, improves a harness there by
rehearsing, and hands the harness, not a policy, to a live agent that acts in short scripts and keeps looking. A
rehearsal can start from a Meta Harness evolved beforehand, and its lessons pass on to the next task. Right: success of
Claude Opus 5.5 on held-out scenes of LIBERO-PRO, LIBERO-Plus and LIBERO-MAX.}
\label{fig:teaser}
\vspace{0.2em}
\end{center}

}]

\begin{abstract}
\ifarxiv Large multimodal models can now act as robot-use agents (RUAs) that read camera images and write code, with no
task-specific training.\else Large multimodal models can now control robots as agents that read camera images and write code, with no
task-specific training.\fi{} Yet in a new scene such an agent sees only a few frames and gets a single attempt. A
program written once from these frames breaks when the scene differs, and an agent that acts live discovers
each mistake only after it has cost real steps. \ifarxiv We present \ours, recursive self-improvement (RSI) for
robot-use agents. The agent rehearses in a world it builds before acting.\else We present \ours, in which the agent rehearses in a world it builds
before acting.\fi{} It turns the first frames into a physics simulation, runs the task there and in perturbed copies, and
writes what it learns into a harness, a playbook of steps, checks and repairs that a new agent follows on the real
robot. On 640 held-out scenes of three robustness benchmarks built on LIBERO, \ours raises Claude Opus 5.5 from 63.3\%
for a program written once and 67.8\% for a live agent to 79.7\%, and to 83.6\% when rehearsal starts from a harness
improved on earlier tasks, ahead of a fine-tuned $\pi_{0.5}$ policy (72.7\%). The gains hold for three agent models and carry over to
bimanual and mobile manipulation and to two physical robots. On a Franka arm, \ours succeeds in all 10 trials, against 5
for a live agent and 0 for a program written once.
\end{abstract}

\section{Introduction}
\label{sec:intro}

Large multimodal models can now control robot arms as \ifarxiv robot-use agents (RUAs)\else agents\fi. Given a task in words and images from the robot's cameras,
such an agent writes programs that call perception and motion functions~\cite{liang2023cap,fu2026capx}, or chooses its
next action step by step~\ifarxiv\cite{chen2026show,chen2026amp,zhang2026minirua}\else\cite{chen2026show,chen2026amp}\fi. It needs no demonstrations or task-specific training, and the
same agent can attempt very different tasks. However, a new scene reaches the agent only as a few camera frames, and the
real world gives it a single attempt. An object that is knocked over or a grasp that slips cannot be undone.

Current agents spend this single attempt in one of two ways, and both have a clear weakness. An agent that writes one
program from the first frames and runs it cannot react when an object is not where it seemed, when a grasp slips, or
when the scene changes during execution\ifarxiv~\cite{zhang2026liberomaxrobotpoliciesadapt,zhang2026robolivemem}\fi. An agent that acts live, running a short script and then looking at the cameras
again, can react, but it meets every problem for the first time on the real robot, where each failed try uses up steps
it cannot get back. Policies trained on demonstrations fail in similar places. $\pi_{0.5}$~\cite{black2025pi05},
fine-tuned on LIBERO, succeeds in 28\% of the LIBERO-PRO scenes in which two objects swap positions.
What all of them lack is a safe place to try the task before acting.

People prepare in such a place. A surgeon rehearses a difficult operation, and a mover measures the staircase before
carrying a sofa. What they take back is not a motion to replay but knowledge: what to check first, what can go wrong and
what to do then. Our key insight is that a \robotagent{} can rehearse in the same way, in a simulation it builds from the
first frames, and that rehearsal should produce such knowledge rather than a policy. We call this \ours
(\cref{fig:teaser}), for \ifarxiv the recursive self-improvement (RSI) of a robot-use agent in worlds it builds
itself\else recursive self-improvement (RSI) in the agent's own world\fi. In \textbf{World Building}, the agent
turns the frames into a physics simulation of the objects that matter and the real robot, with a test that tells when
the task is done. In \textbf{Rehearsal}, it runs the task in this world and in copies whose objects are shifted or moved
during the run. It writes what it learns into a \textbf{Harness}, a playbook for the real attempt: the steps in order, a
check after each, repairs for likely failures, a step budget and tested code. Only the harness reaches the real robot,
where a new agent follows it while watching the cameras, so the world never has to be exact.

Because a harness holds knowledge rather than motions, it carries over to new tasks, and improvement becomes recursive. A
\textbf{Meta Harness}, improved beforehand on separate development tasks, first in worlds the agent built and then on
development scenes, gives every rehearsal a better start (\oursmeta). \textbf{\ourscont} hands the reusable part of each
harness (skills, lessons and how to build the world) to the next task. At test time no part of \ours sees the
simulator's internal state or the benchmark's success signal.

We evaluate on held-out scenes, never used during development, of three robustness benchmarks built on
LIBERO~\cite{liu2023libero}: LIBERO-PRO~\cite{zhou2025liberopro} and LIBERO-Plus~\cite{fei2025liberoplus} change
objects, layouts, instructions, viewpoints, lighting and sensor noise, and LIBERO-MAX~\cite{zhang2026liberomaxrobotpoliciesadapt} also
changes the scene during execution. We further test three agent models, the bimanual RoboDojo
benchmark~\cite{chen2026robodojo} (42 tasks), mobile manipulation in 50 RoboCasa365 kitchens~\cite{nasiriany2026robocasa365},
and two physical robots: a two-arm station with six tasks and a Franka arm with two tasks under a five-trial protocol.
Our contributions are:
\begin{itemize}
\item \textbf{Rehearsal in self-built worlds.} We introduce \ours, a training-free \robotagent{} that rebuilds each new
scene as a physics simulation from its first frames, rehearses the task there, and hands a harness of steps, checks and repairs, not a policy, to the agent that acts on the real robot.
\item \textbf{Knowledge that accumulates.} A Meta Harness evolved beforehand and \ourscont, which passes skills, plans
and lessons from task to task, carry what rehearsal teaches to new scenes, and \ourscont makes each task about 18\%
cheaper.
\item \textbf{Broad gains.} On 640 held-out LIBERO scenes, \ours raises Claude Opus 5.5 from 63.3\% (program written
once) and 67.8\% (live agent) to 79.7\%, and to 83.6\% with the Meta Harness, ahead of a fine-tuned $\pi_{0.5}$ (72.7\%).
The gains hold for three agent models, on RoboDojo (30.9\% against 24.6\%), on RoboCasa365 (42\% against 30\%) and on two
physical robots, with all 10 Franka trials against 5 for a live agent.
\end{itemize}

\section{Related Work}
\label{sec:related}
\begin{figure*}[t]
\centering
\includegraphics[width=\textwidth]{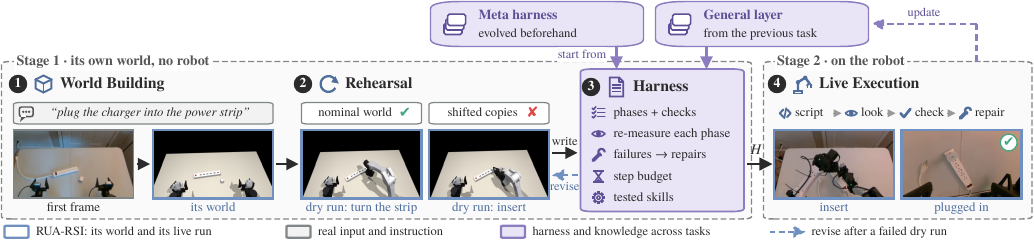}
\vspace{-1.5em}
\caption{\textbf{Overview of \ours,} on the physical robot task ``plug the charger into the power strip''.
\ding{182}~World Building turns the first frames into a world of the agent's own. \ding{183}~Rehearsal runs the task in
this world and in shifted copies. Here a plan with fixed numbers passed in the nominal world and failed in the shifted
copies. \ding{184}~The agent writes what it learns into a Harness, here to re-measure after each phase, and revises it
after every failed dry run. \ding{185}~Only the harness reaches the robot, where a new agent session follows it and keeps
looking (Live Execution). Rehearsal starts from a Meta Harness evolved beforehand or from the general
layer of the previous task. Blue frames: \ours's world and live run. Gray: the real input and the instruction. Lavender: the harness and the
knowledge carried across tasks.}
\label{fig:method}
\end{figure*}

\paragraph{Foundation-model agents for robot control.}
Large models control robots by writing programs over perception and motion primitives~\cite{liang2023cap,fu2026capx}, by
choosing small actions step by step from images~\cite{chen2026show}, or as vision-language-action policies trained on
robot data~\ifarxiv\cite{black2025pi05,gemini2025robotics15,zhang2026robothink,zhang2026roboada}\else\cite{black2025pi05,gemini2025robotics15}\fi. World action models and generative world models predict the
consequences of actions and support planning at test time~\cite{ye2026dreamzero,guo2025ctrlworld,yuan2026beyondvisual}.
Concurrent work lets a generalist model in the control loop learn from practice episodes scored by the
benchmark~\cite{chen2026amp}, and language models use physics simulation to ground reasoning~\cite{liu2023mindseye} and
plan actions~\cite{liu2026simpact}. \textit{Unlike these methods, \ours practises
before it acts, in a world it builds from the first frames, and hands a harness, not a plan or a policy, to a live agent
that keeps observing.}

\paragraph{Real-to-sim-to-real.}
Prior work trains policies in digital
twins built from scans~\cite{torne2024rialto}, in digital cousins assembled from asset libraries~\cite{dai2024acdc}, or
in scenes reconstructed by an agentic pipeline~\cite{li2026agenticrsr}, and guides self-improvement in reconstructed
scenes~\cite{wang2026rpg,yu2026f4r}. Simulation also evaluates real policies~\cite{li2024simpler} and runs robotics
research loops~\cite{hu2026simex}, and agents now generate articulated assets~\cite{zhou2026articraft,cai2026artisan}.
Following the view that a model should be useful rather than exact~\cite{grimm2020value,lambert2020objective},
\textit{in \ours the agent that will act builds the world in minutes from camera frames alone, and the world only has to
expose the failures a harness should guard against.}

\paragraph{Self-improving agents and harnesses.}
Language agents improve from verbal feedback~\cite{shinn2023reflexion} and can recursively improve their own
code~\cite{zelikman2023stop}. In robotics, agents discover and refine skills from real
trials~\cite{lu2026aspire,xiao2026enpire,liu2026recova}, and recent work studies what limits recursive self-improvement on
robots~\cite{wang2026whatstops,lang2026embodirsi,wen2026roborsi,zheng2026dreamrsi}. Meta-Harness~\cite{lee2026metaharness}
optimizes the harness around a model end to end. \textit{In contrast, \ours improves a harness inside worlds the agent
builds for each task, and carries it across tasks through a Meta Harness or a general layer passed on.}

\paragraph{Robustness benchmarks.}
LIBERO~\cite{liu2023libero} measures knowledge transfer for language-specified manipulation. LIBERO-PRO~\cite{zhou2025liberopro}
and LIBERO-Plus~\cite{fei2025liberoplus} perturb its objects, layouts, instructions, cameras, lighting and sensors, and
show that policies trained on LIBERO often memorize it. LIBERO-MAX~\cite{zhang2026liberomaxrobotpoliciesadapt} changes the scene during
execution. \textit{We use held-out scenes of all three.}

\section{\ours}
\label{sec:method}

\subsection{Problem Formulation}
\label{sec:setting}
A task gives the agent a language instruction $\ell$ and the first observations $o_0$ of the robot's cameras: RGB frames
of an overview camera and wrist cameras with their calibration, depth if available, and the robot's proprioception. The agent acts
through a small robot interface $\mathcal{R}$ (observe, Cartesian moves, open and close the gripper, wait) within a step
budget $T$, and the real scene allows a single episode with no reset. Success is a predicate $g$ on the scene that the
agent never observes. The agent $\mathcal{A}$ is a coding agent (\eg Claude Code) in a sandbox with Python and a
terminal. Two simple uses of $\mathcal{A}$ are our baselines. \textbf{Direct}: $\mathcal{A}$ writes one program from
$(\ell, o_0)$, which then runs without supervision. \textbf{Online}: $\mathcal{A}$ acts live, one short script at a time
through $\mathcal{R}$, looking at the cameras after each. \ours adds a first stage without the real scene:
\begin{align}
\text{stage 1:}\quad & W = \textsc{Build}(\ell, o_0),\;\; H = \textsc{Rehearse}(W, H_0), \nonumber\\
\text{stage 2:}\quad & \textsc{Live}(\ell, \mathcal{R}, H),
\end{align}
where $W$ is the agent's world, $H$ a harness, and $H_0$ the harness the rehearsal starts from: empty for \ours, the
Meta Harness for \oursmeta, or the previous task's general layer for \ourscont.

\subsection{Overview}
\label{sec:overview}
As shown in \cref{fig:method}, \ours consists of World Building, Rehearsal and Live Execution, linked by the Harness.
World Building and Rehearsal run in the agent's own world with no access to the real robot. Live Execution receives only
the harness and its skills. Two mechanisms carry knowledge across tasks: the Meta Harness and the general layer of
\ourscont.

\subsection{World Building}
\label{sec:build}
\begin{figure*}[t]
\centering
\includegraphics[width=\textwidth]{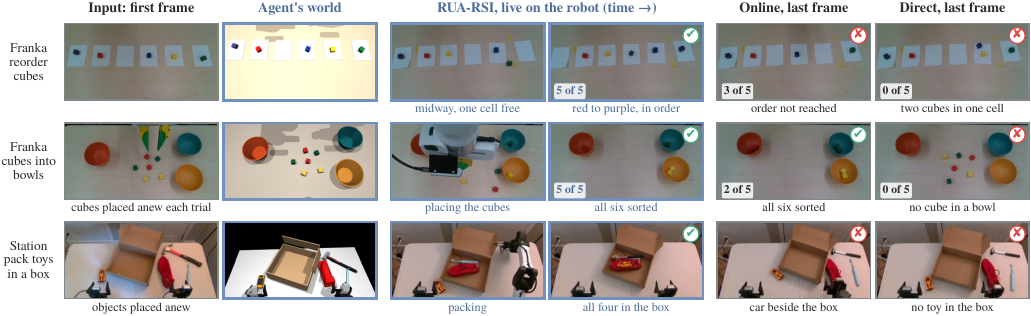}
\vspace{-1.6em}
\caption{\textbf{Rehearsal on two physical robots, against both baselines} with the same agent model. Per task: the
first frame, the agent's world, the live run of \ours, and the last frame of Online and Direct. Franka rows show one
trial per method, with its successes in five trials in the corner.}
\label{fig:physical}
\end{figure*}

A rehearsal needs a world that looks like the scene from the robot's cameras and behaves like the robot. The agent first
identifies what the instruction refers to: it lists the objects it sees with their pixel positions and visual evidence
(label text, color, shape, size), zooms into candidate regions in both cameras, and records the target and the destination.
It then reconstructs the scene as a MuJoCo~\cite{todorov2012mujoco} world with a few world tools. The table plane and the
robot's pose come from the calibration and, when available, depth. Each object that matters becomes a parametric body (a
box, cylinder, bowl, mug, bottle, basket or plate, or an articulated cabinet, microwave or stove) whose position and size
the agent measures by back-projecting pixels into depth or, without depth, by meeting rays of calibrated cameras with
the table plane. An \emph{appearance} tool projects the real frames onto the bodies, and a \emph{compare} tool
renders the world from the robot's cameras next to the real frames with the depth error. The agent corrects its world
until the objects that matter line up.

The agent also writes a success contract: the goal in the task's own terms, a measurable version that it checks in its
world, and how a live agent can see it in the cameras. The robot in every world is fixed by us and behaves like the real
one: real fingers and force limits, object masses of their kind, a force-limited arm, and real control-step costs. By
doing so, a rehearsal in the world fails for the same reasons the real attempt would, even though the world is coarse.

\subsection{Rehearsal and the Harness}
\label{sec:rehearse}
A program tuned in one world would fail in a scene that differs from it, so the agent writes knowledge instead of a
policy. The harness $H$ has four parts: (i) the scene and the goal, with how to recognize the target and the destination
and the success contract, (ii) the plan as phases (\eg locate, grasp, lift, transport, place, release, verify), each with
the script to run, its expected step cost and the check that tells whether it worked, (iii) for each likely failure, how
to recognize it and the repair to try, and (iv) a step budget and what the world could not tell. The scripts call
\emph{skills}, Python functions for one phase each that take positions and sizes as parameters.

To rehearse, the agent runs the phases in its world (a dry run), in shifted copies (objects moved by 1--2\,cm), and in
changing copies that move the target or the destination by 3--6\,cm when the gripper comes near. A milestone trace
(reached, grasped, lifted, over the destination, released, success) shows where a run first failed. The agent fixes a
skill only for failures that would also happen on the real robot, and turns the rest into checks and repairs. It repeats
until the dry runs pass or its time is up. By doing so, the harness encodes what to re-measure and when, which is what the
real scene needs most.

\subsection{Live Execution}
\label{sec:live}

A new agent session receives only the instruction, the harness and the skills. It runs the phases on the real scene one
script at a time, looks at both cameras and the printed checks after each, re-measures and repairs where the scene differs
from the world, and ends by verifying the goal in both cameras. Because the live agent keeps looking, the world only needs
to be good enough to rehearse in.

\subsection{Meta Harness}
\label{sec:meta}
Each rehearsal from an empty harness rediscovers general lessons, so we evolve the starting harness beforehand. On
development scenes disjoint from every test set, a proposer agent reads all earlier versions (harness text, skills, scores
and episode records) and writes a new version, a second model removes anything tied to one scene, and a version is kept
only if it does better on development scenes the proposer never saw. Evolution starts in worlds the agent built for twelve
development scenes, scored by each world's own success check with no real episode and no ground truth, and continues on
live episodes of 24 development scenes. The selected version succeeds on 29 of 32 validation scenes, against 23 for its
starting point. It is frozen, and \oursmeta starts every rehearsal from it.

\subsection{\ourscont}
\label{sec:cont}
Rehearsing every task from scratch is costly, so \ourscont runs \ours along a sequence of test scenes and passes a
\emph{general layer} from each task to the next: a general harness with one section per kind of task, a skill library, a
runnable \emph{plan} per kind of task, a \emph{world recipe} that turns a scene description into a world, and short
lessons, including what the live agent saw that its harness did not expect. Task $k$ instantiates the plan and the recipe
for its own scene instead of writing them again, runs three dry runs in parallel, and updates the layer for the next task
without naming its own objects or positions. A layer is passed on only if its code compiles and its harness stays within
a size limit. No ground truth is used.

\section{Experiments}
\label{sec:exp}

We ask four questions. (Q1) Does rehearsal in a self-built world help a \robotagent{} on new scenes and for other agent
models? (Q2) Where and why does it help? (Q3) Does the knowledge accumulate across
tasks? (Q4) Does it carry over to bimanual and mobile manipulation and to physical robots?

\subsection{Setup}
\label{sec:setup}
\begin{figure*}[t]
\centering
\includegraphics[width=\textwidth]{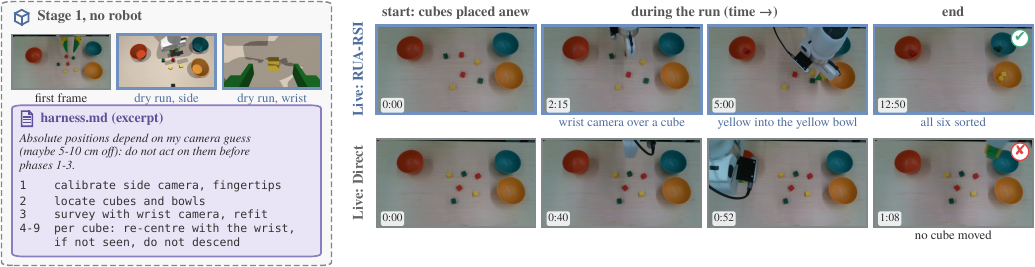}
\vspace{-1.6em}
\caption{\textbf{Rehearsal teaches the agent to re-measure, on a physical robot.} Franka arm, ``put each cube into the bowl
of its color'', with the cubes placed anew before every trial. Left: in stage 1, with no robot, the agent builds its world
from the first frame and rehearses there, also with the side camera moved by up to 6\,cm and 4$^\circ$. Its harness
(excerpt) tells the live agent not to trust positions from the first frame and to re-measure with the wrist camera before
each grasp. Right: the live trials, column by column. \ours finds each cube where it is now and sorts all six. The
program written once by Direct moves no cube.}
\label{fig:qualreal}
\end{figure*}

\paragraph{Benchmarks.} Our main testbed is three robustness benchmarks built on LIBERO~\cite{liu2023libero}, where a
Franka Panda arm performs language-specified tabletop tasks. LIBERO-PRO~\cite{zhou2025liberopro} swaps objects, asks other
tasks in the same scene, rewords instructions and changes appearance. LIBERO-Plus~\cite{fei2025liberoplus} perturbs layout,
camera, initial state, language, lighting, background and sensor noise. LIBERO-MAX~\cite{zhang2026liberomaxrobotpoliciesadapt} changes the
scene \emph{during} execution: the target or receptacle moves, an obstacle appears, the camera shifts, the light or theme
switches, sensor noise starts, or distractors appear. The agent receives the inputs defined above and has one
episode per scene, scored as in LIBERO. We further use the bimanual RoboDojo benchmark~\cite{chen2026robodojo} (42 tasks), 50 held-out RoboCasa365
kitchens~\cite{nasiriany2026robocasa365} with a mobile manipulator, and two physical robots with eight tasks in all.

\paragraph{Held-out scenes.} Methods, prompts and the Meta Harness were developed on separate development sets. The
held-out sets were fixed by a script before any method ran on them: 200 LIBERO-MAX, 160 LIBERO-PRO and 280 LIBERO-Plus
scenes (640 in all). A second round of the same construction brings the total to 1{,}578 scenes.

\paragraph{Agents and baselines.} The main agent is Claude Opus 5.5 in Claude Code at default effort. We also run GPT-6
Astra (Codex) and Gemini 4 Argon. We compare with \textbf{Direct} and \textbf{Online}, which use the
same agent and the same interface, so the only difference is the rehearsal. We also compare with
\textbf{Show-Harness}~\cite{chen2026show}, a zero-shot VLM harness run from its released code with the same model, and
with $\boldsymbol{\pi_{0.5}}$~\cite{black2025pi05}, a vision-language-action model fine-tuned on LIBERO's demonstrations
of the base tasks of all three benchmarks. We compare methods scene by scene and write $+a/{-}b$ for the scenes won by
each side.

\subsection{Main Results}
\label{sec:main}
\begin{figure*}[t]
\centering
\includegraphics[width=0.84\textwidth]{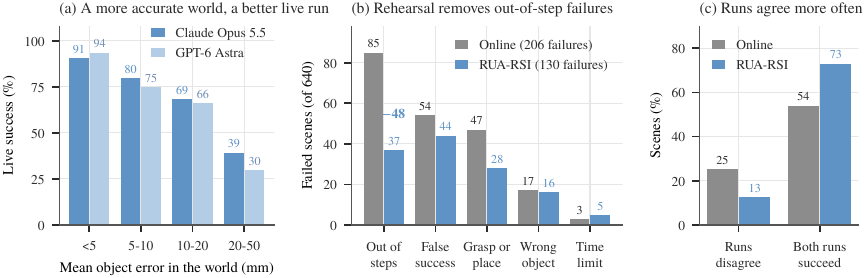}
\vspace{-0.6em}
\caption{\textbf{Why rehearsal helps.} (a) Live success of \ours and \oursmeta by the mean position error of the objects
in the agent's world (1{,}916 Opus and 516 Astra episodes). (b) Failures of Online and \ours on the 640 held-out scenes,
by cause. (c) Two independent runs on the same 260 scenes: how often they disagree and how often both succeed (Online:
four runs, \ours: two runs, averaged over pairs). Claude Opus 5.5 unless noted.}
\label{fig:analysis}
\end{figure*}

\begin{table}[t]
\centering
\caption{\textbf{Rehearsal beats every baseline overall.} Success rate (\%) on 640 held-out scenes with Claude Opus 5.5, one episode per scene. The
number of scenes is given under each benchmark. Best in \textbf{bold}, second \underline{underlined}. Show-Harness is
shown in its most favorable setting.}
\label{tab:main}
\small\setlength{\tabcolsep}{2pt}
\begin{tabularx}{\linewidth}{lYYYY}
\toprule
Method & MAX & PRO & Plus & All\,$\uparrow$ \\
& {\scriptsize(200)} & {\scriptsize(160)} & {\scriptsize(280)} & {\scriptsize(640)} \\
\midrule
\multicolumn{5}{l}{\textit{Trained on LIBERO demonstrations}} \\
$\pi_{0.5}$~\cite{black2025pi05} & 67.0 & 58.1 & \best{85.0} & 72.7 \\
\midrule
\multicolumn{5}{l}{\textit{Same agent, no task-specific training}} \\
Show-Harness~\cite{chen2026show} & 2.0 & 4.4 & 2.1 & 2.7 \\
Direct & 50.5 & 67.5 & 70.0 & 63.3 \\
Online & 69.5 & 64.4 & 68.6 & 67.8 \\
\midrule
\oursrow \ours & \second{78.5} & \second{78.8} & 81.1 & \second{79.7} \\
\oursrow \oursmeta & \best{84.5} & \best{83.1} & \second{83.2} & \best{83.6} \\
\bottomrule
\end{tabularx}
\end{table}

\paragraph{Effect of rehearsal.} \ours outperforms every baseline that uses the same agent on all three benchmarks
(\cref{tab:main}). Rehearsing in a self-built world raises Claude Opus 5.5 from 63.3\% to 79.7\%, and \ours wins
$+138/{-}33$ scenes against Direct. Starting the rehearsal from the Meta Harness raises it further to 83.6\%
($+60/{-}35$ against \ours). The same agent acting live without a world reaches 67.8\%, and \ours beats it scene by scene
($+99/{-}33$ on 540 scenes). Looking at the cameras while acting is thus not enough. The agent also needs to have tried
the task.

\paragraph{Comparison with a VLA and a VLM harness.} $\pi_{0.5}$ leads on LIBERO-Plus, where the scenes stay close to its
training data. When the layout or the task changes it fails. On LIBERO-PRO it succeeds in 27.5\% of the scenes whose
objects swap positions and in 20.0\% of those that ask a different task, against 80.0\% and 85.0\% for \ours. Overall
\ours beats it $+123/{-}78$ without any demonstration. Show-Harness, which moves the arm a few centimeters per
decision, rarely finishes within the budget.

\begin{table}[t]
\centering
\caption{\textbf{Rehearsal helps every agent model.} Success rate (\%) on held-out LIBERO-MAX (100 scenes) and
LIBERO-PRO (160 scenes), and with Opus over both rounds of held-out scenes (1{,}578). The Meta Harness, evolved with
Opus, is used unchanged with Astra and Argon.}
\label{tab:models}
\small\setlength{\tabcolsep}{2pt}
\begin{tabularx}{\linewidth}{lYYYYYY}
\toprule
& \multicolumn{3}{c}{Claude Opus 5.5} & \multicolumn{2}{c}{GPT-6 Astra} & Argon \\
\cmidrule(lr){2-4}\cmidrule(lr){5-6}\cmidrule(lr){7-7}
Method & MAX & PRO & 1{,}578 & MAX & PRO & MAX \\
\midrule
Direct & 45.0 & 67.5 & 60.8 & 37.0 & 56.0 & 56.0 \\
\midrule
\oursrow \ours & \second{79.0} & \second{78.8} & \second{79.5} & \second{75.0} & \second{79.7} & \second{78.0} \\
\oursrow \oursmeta & \best{87.0} & \best{83.1} & \best{82.4} & \best{78.0} & \best{84.2} & \best{87.0} \\
\bottomrule
\end{tabularx}
\end{table}

\paragraph{Other agent models and more scenes.} Rehearsal helps all three models (\cref{tab:models}) and closes most of
the gap between them. Astra's Direct is about 10 points below that of Opus, while their \ours results are level. The Meta
Harness, evolved with Opus, transfers to Astra and Argon unchanged. Over all 1{,}578 held-out scenes, \ours beats Direct
$+377/{-}81$ and \oursmeta beats \ours $+144/{-}98$.

\subsection{Where and Why Rehearsal Helps}
\label{sec:where}

\begin{table}[t]
\centering
\caption{\textbf{Scenes that change during execution.} Success rate on held-out LIBERO-MAX by the event that changes the
scene, with Claude Opus 5.5. $n$: scenes per event. Rehearsal raises success for every event, most when the target or the
receptacle moves.}
\label{tab:events}
\small\setlength{\tabcolsep}{2pt}
\begin{tabularx}{\linewidth}{lcY>{\columncolor{OursRow}}Y>{\columncolor{OursRow}}Y}
\toprule
& & \multicolumn{3}{c}{Success rate (\%)\,$\uparrow$} \\
\cmidrule(lr){3-5}
Event & $n$ & Direct & \ours & \oursmeta \\
\midrule
Target moved      & 26 & 3.8 & \best{57.7} & \second{53.8} \\
Receptacle moved  & 26 & 11.5 & \second{69.2} & \best{73.1} \\
Obstacle inserted & 26 & 57.7 & \second{69.2} & \best{84.6} \\
Camera shift      & 26 & 65.4 & \second{92.3} & \best{96.2} \\
Sensor noise      & 24 & 58.3 & \second{79.2} & \best{91.7} \\
Light switch      & 24 & 79.2 & \second{95.8} & \best{100.0} \\
Theme switch      & 24 & 62.5 & \second{79.2} & \best{87.5} \\
Distractors       & 24 & 70.8 & \second{87.5} & \best{91.7} \\
\bottomrule
\end{tabularx}
\end{table}

\paragraph{Scenes that change.} The gains are largest where a program written from the first frames must break. When
LIBERO-MAX moves the target or the receptacle as the gripper approaches, Direct succeeds in 3.8\% and 11.5\% of the
scenes and \ours in 57.7\% and 69.2\% (\cref{tab:events}). \cref{fig:qualreal} shows the same
mechanism on a physical robot. Rehearsal in changing copies of its world
shows the agent that a grasp planned from the first frame misses a moved object, so its harness re-measures right before
grasping and placing. The live agent, which looks after every phase, carries out this check and recovers.

\paragraph{A better world gives a better live run.} Although the world only has to be good enough to rehearse in, its
quality matters (\cref{fig:analysis}a). When the agent places the objects of its world within 5\,mm on average, the live
stage succeeds in 91\% of the episodes (Astra: 94\%). Between 2 and 5\,cm it succeeds in 39\% (Astra: 30\%), and when the
world leaves out the true target only 2 of 22 episodes succeed. The association holds after controlling for the
benchmark, the method and the task family.

\paragraph{What the harness fixes.} Online, which has no rehearsal, most often fails by running out of steps
(\cref{fig:analysis}b). It discovers slow motions, collisions with furniture and dropped objects only while acting.
Rehearsal cuts these failures from 85 to 37.
Grasp and placement failures also drop from 47 to 28. The remaining failures of \ours are mostly false claims of
success, where the success contract written in stage 1 accepted a near miss. Rehearsal also makes the agent more reliable
(\cref{fig:analysis}c). Two runs of Online on the same scene disagree on a quarter of the scenes and both succeed on 54\%
of them. Two runs of \ours disagree on 13\% and both succeed on 73\%.

\paragraph{Faster execution on the robot.} Rehearsal moves work off the robot. The live stage of \ours takes 2.5 minutes
against 3.2 for Online, with fewer robot steps (222 against 248) and lower API cost (\$0.33 against \$0.43). Rehearsal runs before the robot is needed and brings the cost to \$1.62 per scene, which \ourscont
lowers to \$1.38.

\paragraph{What the worlds teach.} The Meta Harness is first evolved only in worlds that the agent built for twelve
development scenes, with no real episode and no ground truth. Used as is, with no rehearsal on the test scene, it already
lifts the live agent from 67.8\% to 74.8\% on 540 held-out scenes ($+91/{-}53$) at the same cost per episode.

\subsection{\ourscont}
\label{sec:cont-exp}

\begin{figure}[t]
\centering
\includegraphics[width=\linewidth]{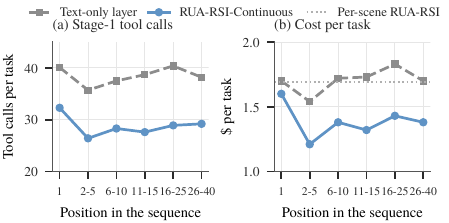}
\vspace{-1.6em}
\caption{\textbf{Rehearsal gets cheaper along a task sequence.} Stage-1 tool calls per task along the sequences
(1{,}080 tasks of LIBERO-MAX, PRO and Plus). Passing runnable plans and a world recipe (\ourscont) makes rehearsal cheaper
from the second task on. Passing only text (harness, skills and lessons) does not. Dashed: per-scene rehearsal on the
same scenes.}
\label{fig:cont}
\end{figure}

We cut each held-out set into sequences of 25 to 40 scenes and run \ourscont along each, from an empty start and from the
Meta Harness (1{,}080 tasks). When the general layer is passed on as text only, every rehearsal still writes its world,
plan and checks from scratch and uses about 38 tool calls at every position (\cref{fig:cont}). With runnable plans and a
world recipe, rehearsal drops to 26 to 29 tool calls from the second task on, for every benchmark and for a second,
independently shuffled order.

\begin{table}[t]
\centering
\caption{\textbf{\ourscont keeps the success of per-scene rehearsal at a lower cost.} Success rate (\%) on the same
held-out scenes and cost per task (\$, averaged over both starts).}
\label{tab:cont}
\small\setlength{\tabcolsep}{2pt}
\begin{tabularx}{\linewidth}{lYYYYY}
\toprule
Method & MAX & PRO & Plus & All\,$\uparrow$ & \$\,$\downarrow$ \\
& {\scriptsize(100)} & {\scriptsize(160)} & {\scriptsize(280)} & {\scriptsize(540)} & \\
\midrule
\multicolumn{6}{l}{\textit{Empty start}} \\
\ours, per scene & 79.0 & 78.8 & 81.1 & 80.0 & 1.69 \\
\oursrow \ourscont & 77.0 & \second{80.0} & \second{83.9} & 81.5 & \best{1.38} \\
\midrule
\multicolumn{6}{l}{\textit{From the Meta Harness}} \\
\oursmeta, per scene & \best{87.0} & \best{83.1} & 83.2 & \second{83.9} & 1.69 \\
\oursrow \ourscont & \second{83.0} & \best{83.1} & \best{90.0} & \best{86.7} & \best{1.38} \\
\bottomrule
\end{tabularx}
\end{table}

\paragraph{Same success at lower cost.} \ourscont keeps the success of per-scene rehearsal at about 18\% lower cost per
task (\cref{tab:cont}) and, from the Meta Harness, reaches 86.7\% over the three benchmarks. On LIBERO-Plus it beats
per-scene \oursmeta, 90.0\% against 83.2\% ($+23/{-}4$). What passes on comes only from earlier agents' own worlds and
cameras, with no ground truth.

\subsection{Bimanual and Mobile Manipulation}
\label{sec:other}
\begin{figure*}[t]
\centering
\includegraphics[width=\textwidth]{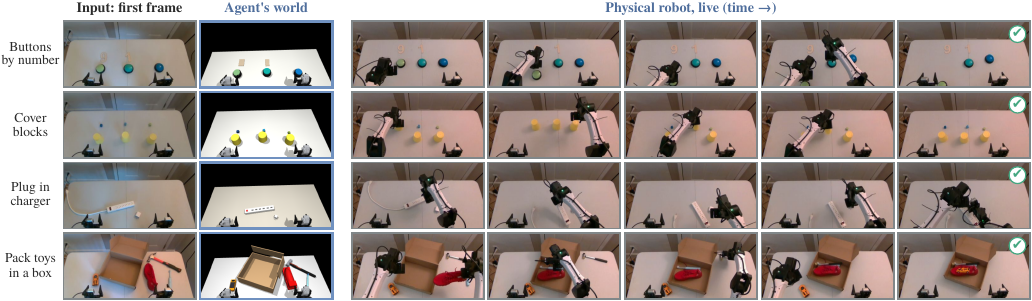}
\vspace{-1.5em}
\caption{\textbf{Four tasks completed on the bimanual station.} Per row: the input frame, the agent's world from the same
camera, and the live run of \ours after an operator placed the objects anew.}
\label{fig:real}
\end{figure*}

\begin{table}[t]
\centering
\caption{\textbf{Rehearsal also helps bimanual and mobile manipulation.} Successes with Claude Opus 5.5 on RoboDojo
(two arms, \ifarxiv the first 285 episodes on 42 tasks, complete run in \cref{app:dojo}\else 285 episodes on 42 tasks run so far, complete results in the supplementary material\fi) and on 50 held-out RoboCasa365 kitchen scenes (mobile
manipulator). ``--'': not run.}
\label{tab:dojo}
\small\setlength{\tabcolsep}{2pt}
\begin{tabularx}{\linewidth}{lYYYY}
\toprule
& \multicolumn{2}{c}{RoboDojo} & \multicolumn{2}{c}{RoboCasa365} \\
\cmidrule(lr){2-3}\cmidrule(lr){4-5}
Method & Succ.\,/\,285 & \%\,$\uparrow$ & Succ.\,/\,50 & \%\,$\uparrow$ \\
\midrule
Direct & -- & -- & 6 & 12.0 \\
Online & 70 & 24.6 & 15 & 30.0 \\
\midrule
\oursrow \ours & \best{88} & \best{30.9} & \second{17} & \second{34.0} \\
\oursrow \oursmeta & -- & -- & \best{21} & \best{42.0} \\
\bottomrule
\end{tabularx}
\end{table}

\paragraph{RoboDojo.} RoboDojo~\cite{chen2026robodojo} is a simulated bimanual benchmark with two ARX X5 arms, a head
camera and two wrist cameras, and 42 tasks. On \ifarxiv the first 285 episodes\else the 285 episodes run so far\fi, \ours succeeds in 88 against 70 for Online ($+38/{-}20$, \cref{tab:dojo}). It is
better on 17 tasks and worse on 5, and its live stage is shorter, 6.5 against 8.5 minutes. \ifarxiv The complete run of 420
episodes per method, 147 successes against 111, is in \cref{app:dojo}.\else The complete results will be
in the supplementary material.\fi

\paragraph{Mobile manipulation in kitchens.} RoboCasa365~\cite{nasiriany2026robocasa365} puts a Panda arm on a wheeled
base in large kitchens with doors, drawers and appliances, and has long composite tasks within 1{,}000 control steps, so
the agent must also drive the base and model the fixtures it reaches into. On 50 held-out scenes,
\ours succeeds in 17, against 15 for Online and 6 for Direct ($+8/{-}6$ and $+13/{-}2$), and gains most
on the atomic tasks (12 of 18 against 9). Starting from a Meta Harness evolved on other kitchen scenes,
\oursmeta succeeds in 21 ($+11/{-}5$ against Online and $+16/{-}1$ against Direct).

\subsection{Physical Robots}
\label{sec:real}

\begin{table}[t]
\centering
\caption{\textbf{Rehearsal beats both baselines on physical robots.} Franka arm: successes in five trials per task.
Bimanual station: \cmark\ the method completed the task, \xmark\ it did not, ``--'' not run.}
\label{tab:real}
\small\setlength{\tabcolsep}{2pt}
\begin{tabularx}{\linewidth}{llYYY}
\toprule
Robot & Task & Direct & Online & \ours \\
\midrule
Franka & Reorder cubes & 0\,/\,5 & 3\,/\,5 & \best{5\,/\,5} \\
1 arm & Cubes into bowls & 0\,/\,5 & 2\,/\,5 & \best{5\,/\,5} \\
 & All trials & 0\,/\,10 & 5\,/\,10 & \best{10\,/\,10} \\
\midrule
Station & Pack toys & \xmark & \xmark & \cmark \\
2 arms & Buttons, cups, charger & -- & -- & \cmark\,\cmark\,\cmark \\
\bottomrule
\end{tabularx}
\end{table}

\paragraph{Robots and tasks.} We use two physical robots that differ in arms, cameras and calibration
(\cref{tab:real}). The \emph{bimanual station} has two 6-DoF arms and three RGB cameras without depth, an overview camera
calibrated once from the robot's own pose and one camera per wrist. Its six tasks are pressing buttons in the order given by number cards,
covering and uncovering blocks with cups, plugging a charger into a power strip, packing four toys into a box with a
given orientation, hanging two mugs on a rack and a three-piece Tower of Hanoi. The \emph{Franka FR3
arm} has a side and a wrist camera, both RGB, with only their intrinsics known, so the harness first
calibrates the side camera from the gripper. Its two tasks are to reorder five cubes on six cells through the empty one in
the fewest moves, and to sort six cubes into bowls by color. On both robots the objects are placed anew after the input
frames, by about 12\,cm on the station and at random before every bowl trial, so the world is never exact.

\paragraph{Franka arm.} All methods use Claude Opus 5.5 with five trials per task, in rounds of one trial per method,
judged by an operator, and every failure counts. Stage 1 runs once per task and keeps the best of several rehearsals,
chosen only in the agents' own worlds. \ours succeeds in all 10 trials, against 5 for Online and none
for Direct, and reorders the cubes in 4.4 minutes per trial against 8.2 for Online, with fewer robot commands (2{,}930 against 3{,}930)
and about a third of the input tokens. Direct's programs put two cubes into
one cell or miss every cube (\cref{fig:physical}), failures that a dry run in the agent's world exposes. On the bowls the
cubes never sit where the world put them, so what carries over is the procedure in the harness, not the positions.

\paragraph{Bimanual station.} GPT-6 Astra runs the live stage at half speed. \ours completes four of the six tasks
(\cref{fig:real}), each time re-measuring the new placement as its harness prescribes. To plug in the charger, the live agent first rotated the power
strip, then used a wrist camera as a side view to align the plug. On the packing task,
Online released the car beside the box and pushed the box, which the task forbids, and Direct placed no toy in the box. Hanging two mugs and the Tower of Hanoi remain open.

\section{Conclusion}
\label{sec:conclusion}
We presented \ours, a \robotagent{} that rehearses each new task in a world it builds from its first frames and hands what
it learns to a live agent as a harness. Rehearsal turns the single real attempt into many attempts in the agent's own
world, and because the harness holds procedures, checks and repairs rather than positions, it carries over to scenes that
differ from that world. With the Meta Harness and \ourscont, this knowledge accumulates across tasks at a lower cost. On
1{,}578 held-out scenes, three agent models, bimanual and mobile manipulation and two physical robots, rehearsal makes the agent more successful than
without it, and on LIBERO than a fine-tuned policy, most of all when the scene changes during execution. The same recipe served five robots, two of
them physical. Training-free \robotagent{}s thus gain
from experience before they act, without any demonstrations.

\paragraph{Limitations.} Rehearsal takes about eight minutes and four times the cost of a live agent per scene, which
task sequences reduce but do not remove. Our worlds use parametric shapes whose contacts are more forgiving than real
ones, so a grasp that holds in the world can still slip on the real arm. Our physical evaluation covers eight tasks on two
robots, and longer physical studies and contact models fitted on the robot are natural next steps.

\section*{Acknowledgements}
We thank SE3 Labs (\url{https://se3labs.ai}) for providing data collection and real-world robotic evaluation infrastructure that
supported this research.

\section*{LLM Usage Statement}
We used ChatGPT and Claude to assist with language polishing and improving the readability of this manuscript, and to give
feedback on the manuscript. The authors are fully responsible for all research ideas, experimental results, and claims
presented in this paper.

{
    \small
    \bibliographystyle{ieeenat_fullname}
    \bibliography{main_arxiv}

@inproceedings{liang2023cap,
  title     = {Code as Policies: Language Model Programs for Embodied Control},
  author    = {Liang, Jacky and Huang, Wenlong and Xia, Fei and Xu, Peng and Hausman, Karol and Ichter, Brian and Florence, Pete and Zeng, Andy},
  booktitle = {IEEE International Conference on Robotics and Automation (ICRA)},
  year      = {2023}
}

@article{fu2026capx,
  title   = {{CaP-X}: A Framework for Benchmarking and Improving Coding Agents for Robot Manipulation},
  author  = {Fu, Letian and Yu, Justin and El-Refai, Karim and Kou, Ethan and Xue, Haoru and Huang, Huang and Xiao, Wenli and Wang, Guanzhi and Niu, Dantong and Li, Fei-Fei and Shi, Guanya and Wu, Jiajun and Sastry, Shankar and Zhu, Yuke and Goldberg, Ken and Fan, Linxi},
  journal = {arXiv preprint arXiv:2603.22435},
  year    = {2026},
  url     = {https://arxiv.org/abs/2603.22435}
}

@article{li2026agenticrsr,
  title   = {Agentic {RSR}: Real-to-Sim-to-Real through Scene Reconstruction and Execution-Grounded Robot Policies},
  author  = {Li, Yihan and Feng, Yating and Sun, Shengjiu and Chen, Jianing and Ren, Hao and Yang, Bowen and Xu, Weisheng and Wu, Qiwei and Cheng, Hui and Xu, Renjing},
  journal = {arXiv preprint arXiv:2610.10479},
  year    = {2026},
  url     = {https://arxiv.org/abs/2610.10479}
}

@article{wang2026rpg,
  title   = {Reconstruct, Practice, Go Real: Guided Self-Improvement for Embodied Agents},
  author  = {Wang, Yen-Jen and Jiang, Haozhe and Deng, Shuying and Xue, Haoru and Ye, Weirui and Duan, Rocky and Haghtalab, Nika and Sastry, S. Shankar and Abbeel, Pieter and Qi, Haozhi},
  journal = {arXiv preprint arXiv:2610.02204},
  year    = {2026},
  url     = {https://arxiv.org/abs/2610.02204}
}

@article{hu2026simex,
  title   = {{SimEX}: Simulation-Integrated Robotics AutoResearch},
  author  = {Hu, Jiaheng and Mart{\'i}n-Mart{\'i}n, Roberto and Stone, Peter and Duan, Rocky and Jiang, Zhenyu and Shi, Guanya},
  journal = {arXiv preprint arXiv:2609.38982},
  year    = {2026},
  url     = {https://arxiv.org/abs/2609.38982}
}

@inproceedings{torne2024rialto,
  title     = {Reconciling Reality through Simulation: A Real-to-Sim-to-Real Approach for Robust Manipulation},
  author    = {Torne, Marcel and Simeonov, Anthony and Li, Zechu and Chan, April and Chen, Tao and Gupta, Abhishek and Agrawal, Pulkit},
  booktitle = {Robotics: Science and Systems (RSS)},
  year      = {2024}
}

@inproceedings{dai2024acdc,
  title     = {Automated Creation of Digital Cousins for Robust Policy Learning},
  author    = {Dai, Tianyuan and Wong, Josiah and Jiang, Yunfan and Wang, Chen and Gokmen, Cem and Zhang, Ruohan and Wu, Jiajun and Fei-Fei, Li},
  booktitle = {Conference on Robot Learning (CoRL)},
  year      = {2024}
}

@article{xiao2026enpire,
  title   = {{ENPIRE}: Agentic Robot Policy Self-Improvement in the Real World},
  author  = {Xiao, Wenli and Xie, Jia and Zhang, Tonghe and Lin, Haotian and Fu, Letian and Xue, Haoru and Lu, Jalen and Yang, Yi and Dai, Cunxi and Wang, Zi and Wu, Jimmy and Wang, Guanzhi and Sastry, S. Shankar and Goldberg, Ken and Fan, Linxi and Zhu, Yuke and Shi, Guanya},
  journal = {arXiv preprint arXiv:2606.19980},
  year    = {2026},
  url     = {https://arxiv.org/abs/2606.19980}
}

@article{lu2026aspire,
  title   = {{ASPIRE}: Agentic Skills Discovery for Robotics},
  author  = {Lu, Runyu and Wu, Yubo and Kou, Ethan and Fu, Letian and Xiao, Wenli and Mandlekar, Ajay and Xu, Yinzhen and Shi, Guanya and Goldberg, Ken and Chen, Ang and Chowdhury, Mosharaf and Zhu, Yuke and Fan, Linxi and Wang, Guanzhi},
  journal = {arXiv preprint arXiv:2607.00272},
  year    = {2026},
  url     = {https://arxiv.org/abs/2607.00272}
}

@article{zelikman2023stop,
  title   = {Self-Taught Optimizer ({STOP}): Recursively Self-Improving Code Generation},
  author  = {Zelikman, Eric and Lorch, Eliana and Mackey, Lester and Kalai, Adam Tauman},
  journal = {arXiv preprint arXiv:2310.02304},
  year    = {2023},
  url     = {https://arxiv.org/abs/2310.02304}
}

@article{wang2026whatstops,
  title   = {What Stops Recursive Self-Improvement in Robotics? Lessons from 123 Rounds of Agentic Skill Discovery},
  author  = {Wang, Jiaming},
  journal = {arXiv preprint arXiv:2609.31760},
  year    = {2026},
  url     = {https://arxiv.org/abs/2609.31760}
}

@article{zheng2026dreamrsi,
  title   = {Dream-{RSI}: Recursive Self-Improvement through Evolving Worlds},
  author  = {Zheng, Tong and Wu, Xidong and Zhang, Zheng and He, Zhankui and Zhang, Chaoyi and Coleman, Benjamin and others},
  journal = {arXiv preprint arXiv:2609.14858},
  year    = {2026},
  url     = {https://arxiv.org/abs/2609.14858}
}

@inproceedings{liu2023libero,
  title     = {{LIBERO}: Benchmarking Knowledge Transfer for Lifelong Robot Learning},
  author    = {Liu, Bo and Zhu, Yifeng and Gao, Chongkai and Feng, Yihao and Liu, Qiang and Zhu, Yuke and Stone, Peter},
  booktitle = {Advances in Neural Information Processing Systems (NeurIPS) Datasets and Benchmarks Track},
  year      = {2023}
}

@article{zhou2025liberopro,
  title   = {{LIBERO-PRO}: Towards Robust and Fair Evaluation of Vision-Language-Action Models Beyond Memorization},
  author  = {Zhou, Xueyang and Xu, Yangming and Tie, Guiyao and Chen, Yongchao and Zhang, Guowen and Chu, Duanfeng and Zhou, Pan and Sun, Lichao},
  journal = {arXiv preprint arXiv:2510.03827},
  year    = {2025},
  url     = {https://arxiv.org/abs/2510.03827}
}

@article{fei2025liberoplus,
  title   = {{LIBERO-Plus}: In-depth Robustness Analysis of Vision-Language-Action Models},
  author  = {Fei, Senyu and Wang, Siyin and Shi, Junhao and Dai, Zihao and Cai, Jikun and Qian, Pengfang and Ji, Li and He, Xinzhe and Zhang, Shiduo and Fei, Zhaoye and Fu, Jinlan and Gong, Jingjing and Qiu, Xipeng},
  journal = {arXiv preprint arXiv:2510.13626},
  year    = {2025},
  url     = {https://arxiv.org/abs/2510.13626}
}

@inproceedings{todorov2012mujoco,
  title     = {{MuJoCo}: A Physics Engine for Model-Based Control},
  author    = {Todorov, Emanuel and Erez, Tom and Tassa, Yuval},
  booktitle = {IEEE/RSJ International Conference on Intelligent Robots and Systems (IROS)},
  pages     = {5026--5033},
  year      = {2012}
}

@inproceedings{zhang2026liberomaxrobotpoliciesadapt,
  title     = {{LIBERO-MAX}: Do Robot Policies Adapt When the World Changes?},
  author    = {Zhang, Yunbei and Jin, Zijian and Wang, Janet and Zhang, Xilun and Zhang, Yuyou and Liu, Yuanzhe and Zhang, Zhenyu and Zhang, Daoan and Niu, Shuaicheng and Lourentzou, Ismini and Hamm, Jihun and Ye, Weirui and Pavone, Marco},
  booktitle = {NeurIPS 2026 Workshop on Robot Learning with World Models},
  year      = {2026}
}

@article{chen2026show,
  title   = {{Show-Harness}: Just a {VLM} Agent Can Play Robots},
  author  = {Chen, Yanzhe and Bai, Zechen and Cao, Zhijun and Zeng, Wenzheng and Lin, Kevin Qinghong and Lin, Yiqi and Liang, Guoqiang and Ma, Kevin Yuchen and Huang, Qiming and Shou, Mike Zheng},
  journal = {arXiv preprint arXiv:2609.10522},
  year    = {2026},
  url     = {https://arxiv.org/abs/2609.10522}
}

@article{yu2026f4r,
  title   = {{F4R}: Failure-Driven Recognition, Reconstruction, Refinement, and Redeployment for Continual Robot Self-Improvement},
  author  = {Yu, Zhuoyuan and Wang, Jiacheng and Liu, Tianle and Ren, Yihua and Yu, Peng and Bai, Chen and Zhang, Ziheng and Jia, Yufei and Jia, Jindou and Zhang, Yuhang and Zhang, Xinrui and Yujing, Shang and Chen, Yuxiang and Zhou, Chuhao and Wang, Tiancai and Yang, Jianfei},
  journal = {arXiv preprint arXiv:2609.35575},
  year    = {2026},
  url     = {https://arxiv.org/abs/2609.35575}
}

@article{liu2026recova,
  title   = {{Recova}: Agent-Guided Failure Recovery for Autonomous Robotic Manipulation},
  author  = {Liu, Isabella and Cheng, An-Chieh and Bjorck, Johan and Yu, Zhiding and Yin, Hongxu and Kautz, Jan and Fan, Linxi and Zhu, Yuke and Liu, Sifei},
  journal = {arXiv preprint arXiv:2610.01178},
  year    = {2026},
  url     = {https://arxiv.org/abs/2610.01178}
}

@inproceedings{liu2026simpact,
  title     = {{SIMPACT}: Simulation-Enabled Action Planning using Vision-Language Models},
  author    = {Liu, Haowen and Yao, Shaoxiong and Chen, Haonan and Gao, Jiawei and Mao, Jiayuan and Huang, Jia-Bin and Du, Yilun},
  booktitle = {Proceedings of the IEEE/CVF Conference on Computer Vision and Pattern Recognition (CVPR)},
  pages     = {20790--20801},
  year      = {2026}
}

@article{cai2026artisan,
  title   = {Towards Physically Grounded Articulated {3D} Assets: A Multi-Agent Pipeline and Benchmark},
  author  = {Cai, Xudong and Zhu, Ruijie and Shang, Haoliang and Li, Ruining and Pollefeys, Marc and Wu, Shangzhe and Vedaldi, Andrea and Zheng, Chuanxia},
  journal = {arXiv preprint arXiv:2610.13947},
  year    = {2026},
  url     = {https://arxiv.org/abs/2610.13947}
}

@inproceedings{zhou2026articraft,
  title     = {Articraft: An Agentic System for Scalable Articulated {3D} Asset Generation},
  author    = {Zhou, Matt and Li, Ruining and Lyu, Xiaoyang and Song, Zhaomou and Huang, Zhening and Zheng, Chuanxia and Rupprecht, Christian and Vedaldi, Andrea and Wu, Shangzhe},
  booktitle = {Advances in Neural Information Processing Systems (NeurIPS)},
  year      = {2026}
}

@inproceedings{shinn2023reflexion,
  title     = {Reflexion: Language Agents with Verbal Reinforcement Learning},
  author    = {Shinn, Noah and Cassano, Federico and Berman, Edward and Gopinath, Ashwin and Narasimhan, Karthik and Yao, Shunyu},
  booktitle = {Advances in Neural Information Processing Systems (NeurIPS)},
  year      = {2023}
}

@article{gemini2025robotics15,
  title   = {Gemini Robotics 1.5: Pushing the Frontier of Generalist Robots with Advanced Embodied Reasoning, Thinking, and Motion Transfer},
  author  = {{Gemini Robotics Team}},
  journal = {arXiv preprint arXiv:2510.03342},
  year    = {2025},
  url     = {https://arxiv.org/abs/2510.03342}
}

@article{black2025pi05,
  title   = {$\pi_{0.5}$: a Vision-Language-Action Model with Open-World Generalization},
  author  = {{Physical Intelligence} and Black, Kevin and Brown, Noah and Darpinian, James and Dhabalia, Karan and Driess, Danny and others},
  journal = {arXiv preprint arXiv:2504.16054},
  year    = {2025},
  url     = {https://arxiv.org/abs/2504.16054}
}

@article{ye2026dreamzero,
  title   = {World Action Models are Zero-shot Policies},
  author  = {Ye, Seonghyeon and Ge, Yunhao and Zheng, Kaiyuan and Gao, Shenyuan and Yu, Sihyun and others},
  journal = {arXiv preprint arXiv:2602.15922},
  year    = {2026},
  url     = {https://arxiv.org/abs/2602.15922}
}

@article{guo2025ctrlworld,
  title   = {{Ctrl-World}: A Controllable Generative World Model for Robot Manipulation},
  author  = {Guo, Yanjiang and Shi, Lucy Xiaoyang and Chen, Jianyu and Finn, Chelsea},
  journal = {arXiv preprint arXiv:2510.10125},
  year    = {2025},
  url     = {https://arxiv.org/abs/2510.10125}
}

@article{yuan2026beyondvisual,
  title   = {Beyond Visual Quality: A Study of Test-Time Planning with World Action Models},
  author  = {Yuan, Jianhao and Yuan, Yu and Ramtoula, Benjamin and Vierling, Lukas and Newman, Paul and Kunze, Lars and Torr, Philip and De Martini, Daniele},
  journal = {arXiv preprint arXiv:2609.24745},
  year    = {2026},
  url     = {https://arxiv.org/abs/2609.24745}
}

@inproceedings{li2024simpler,
  title     = {Evaluating Real-World Robot Manipulation Policies in Simulation},
  author    = {Li, Xuanlin and Hsu, Kyle and Gu, Jiayuan and Pertsch, Karl and Mees, Oier and Walke, Homer Rich and Fu, Chuyuan and Lunawat, Ishikaa and Sieh, Isabel and Kirmani, Sean and Levine, Sergey and Wu, Jiajun and Finn, Chelsea and Su, Hao and Vuong, Quan and Xiao, Ted},
  booktitle = {Conference on Robot Learning (CoRL)},
  year      = {2024}
}

@inproceedings{liu2023mindseye,
  title     = {Mind's Eye: Grounded Language Model Reasoning through Simulation},
  author    = {Liu, Ruibo and Wei, Jason and Gu, Shixiang Shane and Wu, Te-Yen and Vosoughi, Soroush and Cui, Claire and Zhou, Denny and Dai, Andrew M.},
  booktitle = {International Conference on Learning Representations (ICLR)},
  year      = {2023}
}

@inproceedings{grimm2020value,
  title     = {The Value Equivalence Principle for Model-Based Reinforcement Learning},
  author    = {Grimm, Christopher and Barreto, Andr{\'e} and Singh, Satinder and Silver, David},
  booktitle = {Advances in Neural Information Processing Systems (NeurIPS)},
  year      = {2020}
}

@inproceedings{lambert2020objective,
  title     = {Objective Mismatch in Model-based Reinforcement Learning},
  author    = {Lambert, Nathan and Amos, Brandon and Yadan, Omry and Calandra, Roberto},
  booktitle = {Learning for Dynamics and Control (L4DC)},
  year      = {2020}
}

@article{lang2026embodirsi,
  title   = {{EmbodiRSI}: Recursive Self-Improvement for Data-Efficient Robot Adaptation},
  author  = {Lang, Haoran and Lu, Haotao and Sang, Shiyu and Luo, Haoyang and Chen, Guo and Li, Qun and Yu, Jingyi and Shi, Ye and Wang, Jingya},
  journal = {arXiv preprint arXiv:2609.38905},
  year    = {2026},
  url     = {https://arxiv.org/abs/2609.38905}
}

@article{wen2026roborsi,
  title   = {{RoboRSI}: Stable, Efficient, and Reusable Robot Self-Evolution in Complex Real-World Environments},
  author  = {Wen, Zimo and Chen, Yijin and Cao, Yuxuan and Chen, Wendi and Zou, Yanwen and Yu, Wenye and Kuang, Fuhang and Xue, Han and Lv, Jun and Wen, Chuan and Lu, Cewu},
  journal = {arXiv preprint arXiv:2610.12424},
  year    = {2026},
  url     = {https://arxiv.org/abs/2610.12424}
}

@article{lee2026metaharness,
  title   = {{Meta-Harness}: End-to-End Optimization of Model Harnesses},
  author  = {Lee, Yoonho and Nair, Roshen and Zhang, Qizheng and Lee, Kangwook and Khattab, Omar and Finn, Chelsea},
  journal = {arXiv preprint arXiv:2603.28052},
  year    = {2026}
}

@article{chen2026amp,
  title   = {On Agentic Manipulation Policies},
  author  = {Chen, Chen and Bagherieh, Omid and Appiah Balaji, Naveen Nikamanth and Gonzalez, Jesse T. and Heravi, Negin and Islam, Fahad and Li, Xueting and Regli, Jean-Baptiste and Ren, Kejia and {\v{S}}vec, Petr and Yoon, David J. and M{\"u}ller, Matthias and Koltun, Vladlen},
  journal = {arXiv preprint arXiv:2611.09892},
  year    = {2026}
}

@article{chen2026robodojo,
  title   = {{RoboDojo}: A Unified Sim-and-Real Benchmark for Comprehensive Evaluation of Generalist Robot Manipulation Policies},
  author  = {Chen, Tianxing and Chen, Yue and Li, Zixuan and Tang, Junyuan and Su, Kailun and others},
  journal = {arXiv preprint arXiv:2607.04434},
  year    = {2026}
}

@inproceedings{nasiriany2026robocasa365,
  title     = {{RoboCasa365}: A Large-Scale Simulation Framework for Training and Benchmarking Generalist Robots},
  author    = {Nasiriany, Soroush and Nasiriany, Sepehr and Maddukuri, Abhiram and Zhu, Yuke},
  booktitle = {International Conference on Learning Representations (ICLR)},
  year      = {2026}
}

@misc{zhang2026robothink,
  title  = {{RoboThink}: Let the Agent Think, Let the Policy Act},
  author = {Zhang, Yunbei and Jin, Zijian and Wang, Janet and Zhao, Xingchen and Zhang, Zhenyu and Ye, Weirui and Du, Yilun},
  year   = {2026},
  howpublished = {\mbox{\url{https://robo-think.github.io}}}
}

@misc{zhang2026roboada,
  title  = {{RoboAda}: Adapting Frozen Robot Policies at Test Time to Physics They Cannot See},
  author = {Zhang, Yunbei and Jin, Zijian and Niu, Shuaicheng and Chen, Baian and Ye, Weirui and Hamm, Jihun and Du, Yilun},
  year   = {2026},
  howpublished = {\url{https://roboada.github.io}}
}

@article{zhang2026robolivemem,
  title   = {{RoboLiveMem}: Is Robot Memory Solved When the World Does Not Wait?},
  author  = {Zhang, Yunbei and Zhang, Yuyou and Wang, Janet and Liu, Ming and Li, Yijiang and Wang, Yikai and Ye, Weirui and Zhao, Ding and Hamm, Jihun},
  journal = {arXiv preprint arXiv:2611.30047},
  year    = {2026}
}

@misc{zhang2026minirua,
  title  = {{mini-RUA}: A Minimal Robot-Use Agent},
  author = {Zhang, Yunbei},
  year   = {2026},
  howpublished = {\url{https://github.com/yunbeiz/mini-RUA}}
}
}

\clearpage
% Supplementary material: remove these pages from the main submission PDF.
% Supplementary material (appendix). For submission, move these pages into the separate supplementary PDF.
\ifarxiv\else\clearpage\fi
\appendix
\ifarxiv\setlength{\intextsep}{9pt plus 2pt minus 2pt}\fi   % arXiv: right after the references, slightly tighter floats
\renewcommand{\thetable}{A\arabic{table}}
\renewcommand{\thefigure}{A\arabic{figure}}
\setcounter{table}{0}
\setcounter{figure}{0}
\makeatletter   % float pages of the appendix: stack the floats at the top
\setlength{\@fptop}{0pt}\setlength{\@fpsep}{12pt plus 2pt}\setlength{\@fpbot}{0pt plus 1fil}
\setlength{\@dblfptop}{0pt}\setlength{\@dblfpsep}{12pt plus 2pt}\setlength{\@dblfpbot}{0pt plus 1fil}
\makeatother

\section{Benchmarks and held-out scenes}
\label{app:bench}
\ifarxiv\else Citations, and figure and table numbers without an ``A'', refer to the main paper. \fi{}All three benchmarks extend LIBERO~\cite{liu2023libero}, whose four suites (Spatial, Object, Goal and Long) have ten tasks
each, with budgets of 220, 280, 300 and 520 control steps at 20\,Hz. The agent never sees the simulator state.
LIBERO-PRO~\cite{zhou2025liberopro} swaps the objects' positions (\emph{swap}), asks a different task in the same scene
(\emph{task}), rewords the instruction (\emph{lan}) or changes the objects' appearance (\emph{object}).
LIBERO-Plus~\cite{fei2025liberoplus} perturbs seven factors at five levels, and we take five easy (level 1 or 2) and
five hard (level 4 or 5) scenes per suite and factor. The Lite track of
LIBERO-MAX~\cite{zhang2026liberomaxrobotpoliciesadapt} has 800 cases with eight event types that occur during execution.

Methods, prompts and the Meta Harness were developed on separate sets (LIBERO-PRO 80, LIBERO-Plus 112 and LIBERO-MAX 100
scenes). The held-out sets (\cref{tab:sets}) were written by a script from metadata alone before any method ran on them,
and share no scene with the development sets.

\begin{table}[h]
\centering
\caption{\textbf{Held-out scenes.} Round 1 is \cref{tab:main}. Round 2 adds new scenes of the same design. Results over
both rounds use the 1{,}578 scenes on which every method has a result.}
\label{tab:sets}
\footnotesize\setlength{\tabcolsep}{5pt}
\begin{tabularx}{\linewidth}{lcc>{\raggedright\arraybackslash}X}
\toprule
Benchmark & Round 1 & Round 2 & Design \\
\midrule
LIBERO-MAX  & 200 & 500 & 8 event types \\
LIBERO-PRO  & 160 & 160 & 4 perturbations $\times$ 4 suites \\
LIBERO-Plus & 280 & 280 & 7 factors $\times$ 4 suites \\
\midrule
Total       & 640 & 940 & \\
\bottomrule
\end{tabularx}
\end{table}

\begin{figure}[h]
\centering
\includegraphics[width=\linewidth]{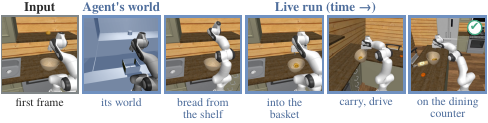}
\vspace{-1.6em}
\caption{\textbf{Mobile manipulation in a kitchen.} \ours on a held-out RoboCasa365 task: bread from the cabinet into
the basket, then the basket to the dining counter.}
\label{fig:casa}
\end{figure}

\paragraph{RoboCasa365.} We use 50 held-out kitchen scenes of RoboCasa365~\cite{nasiriany2026robocasa365}, one per task,
fixed by seed before any run: 18 atomic tasks, 16 composite tasks from its seen set and 16 from its unseen set
(\cref{fig:casa}). The robot is a Panda arm on a wheeled base. The agent sees three RGB-D cameras on the base and one on
the hand, drives the base through the same interface, and has RoboCasa's budget of 1{,}000 control steps. In stage 1 the
dry runs put this robot, with its controller, into the agent's world. All methods use Claude Opus 5.5 at default effort,
and the live stage of \ours is limited to 30 minutes. The Meta Harness for RoboCasa365 is evolved as in Phase 2 of
\cref{app:meta}, on 24 development scenes drawn with other seeds from 24 of the 50 tasks, so no held-out scene is seen.
On the 26 tasks absent from development, \oursmeta succeeds in 9 scenes, Online in 8 and Direct in 3.

\section{Methods and settings}
\label{app:methods}
All agents run in the same sandbox with the same tools and robot interface, one episode per scene. Claude Opus 5.5 runs in
Claude Code and GPT-6 Astra in Codex, both at their default reasoning effort. Direct has 20 minutes to write its program.
Online acts live for up to 40 minutes. \ours has 40 minutes for stage 1 and 30 for the live stage. \cref{tab:cost} splits
the time and cost of each scene into stage 1 and the live stage on the robot.

\begin{table*}[t]
\centering
\caption{\textbf{Time and cost per scene}, split into stage 1 (no robot) and the live stage on the robot. Means over the
640 held-out scenes with Claude Opus 5.5. Direct's live time includes writing and running its program. \ourscont starts
from the Meta Harness on the scenes of \cref{tab:cont}, with costs averaged over both starts as there. ``--'': no
stage 1. Lowest live values in \textbf{bold}.}
\label{tab:cost}
\footnotesize\setlength{\tabcolsep}{2pt}
\begin{tabularx}{\linewidth}{lYYYYYYY}
\toprule
& & \multicolumn{2}{c}{Agent minutes} & Robot & \multicolumn{3}{c}{API cost (\$)} \\
\cmidrule(lr){3-4}\cmidrule(lr){6-8}
Method & Success (\%)\,$\uparrow$ & stage 1 & live\,$\downarrow$ & steps\,$\downarrow$ & stage 1 & live\,$\downarrow$ & total \\
\midrule
Direct      & 63.3 & -- & 2.3 & \textbf{218} & -- & 0.29 & 0.29 \\
Online      & 67.8 & -- & 3.2 & 248 & -- & 0.43 & 0.43 \\
\midrule
\oursrow \ours       & 79.7 & 7.8 & 2.5 & 222 & 1.29 & 0.33 & 1.62 \\
\oursrow \oursmeta   & 83.6 & 7.4 & \textbf{1.9} & 224 & 1.47 & \textbf{0.28} & 1.75 \\
\oursrow \ourscont   & 86.7 & 5.3 & 2.1 & 233 & 1.10 & \textbf{0.28} & 1.38 \\
\bottomrule
\end{tabularx}
\end{table*}

\begin{figure*}[t]
\centering
\includegraphics[width=\textwidth]{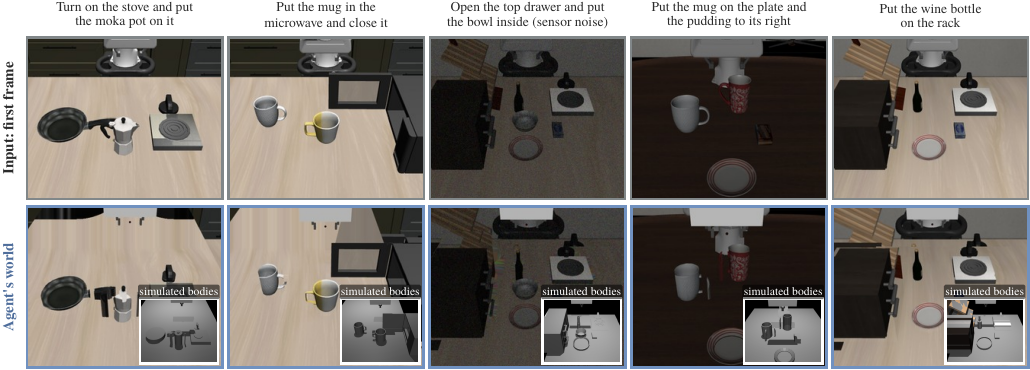}
\vspace{-1.6em}
\caption{\textbf{Worlds built by the agent from the first frame alone.} Top: the first frame of the overview camera for
five held-out LIBERO-MAX scenes, the only view of the scene in stage 1. Bottom: the agent's world, rendered from the same
camera, with the real frames projected onto its bodies. Inset: the simulated bodies alone. The third scene is under
sensor noise.}
\label{fig:worlds}
\end{figure*}

\paragraph{World tools.} The agent builds its world with a few command-line tools (\cref{fig:worlds}). \emph{Segment}
splits the depth image above the table into object blobs with their 3D extents. \emph{Build} adds a parametric body to the
MuJoCo world: a box, cylinder, bowl, plate, mug, bottle, basket or tray, or a cabinet with drawers, a microwave with a door
or a knob, each with a position, yaw, size and color. \emph{Appearance} projects the real frames onto the bodies, the table
and the background. \emph{Compare} renders the world next to the real frames, with the color and depth errors. A
\emph{practice} runner executes a dry run in the world, optionally with the objects shifted by 1--2\,cm or with the target
or destination moved by 3--6\,cm when the gripper comes near, and returns the milestones of the run (reached, grasped,
lifted, over the destination, released) and the world's own success check. Over 310 agent-built worlds, the median world
matches the real overview frame with an SSIM of 0.83 once appearance is added.

\paragraph{The robot in the world.} The world's robot is fixed by us, not written by the agent: the real Panda fingers,
objects of 5--140\,g as in LIBERO, a force-limited arm and the real controller's timing, so a move costs as many steps in
the world as in the scene.

\paragraph{Harness.} A harness is a Markdown file with four parts, and its scripts call a Python skill library.
(i)~\emph{Scene and goal}: each relevant object with its pixel positions, its estimated position and size with a
confidence, the visual evidence for its identity, and the success contract. (ii)~\emph{Phases}: for each phase the script
to run, its expected step cost and the printed check that decides whether to continue. (iii)~\emph{Failures}: what each
likely failure looks like in the frames or the checks, and its repair. (iv)~\emph{Budget}: steps per phase with a reserve
for repairs, and what the world could not tell. Skills end with the robot at rest and print what the checks need.

\section{Meta Harness}
\label{app:meta}
\paragraph{Phase 1: in agent-built worlds.} Starting from an empty harness, a proposer agent (Claude Opus 5.5) writes a
new version after reading all earlier versions with their scores and episode logs. Each version is scored by live agents
acting in the worlds that the agent built in stage 1 for twelve LIBERO-MAX development scenes, under the same
randomization as rehearsal, and by each world's own success check. No benchmark episode and no simulator state is used.
The first proposals found from the world logs alone what we had previously written by hand: re-measure before grasping
and before placing, bound the length of each move, locate objects as blobs in depth, and choose the grasp height from the
measured object size.

\paragraph{Phase 2: on development episodes.} Evolution continues from the best world-evolved version with live agents on
24 development scenes, 8 from each benchmark. Here the logs given to the proposer include the development episodes'
simulator state. A version is kept only if it scores higher on 32 validation scenes that the proposer never sees. The
selected version succeeds on 29 of them, against 23 for its starting point, and is frozen before any held-out run. No
held-out episode reaches the proposer.

\section{\ourscont}
\label{app:cont}
Each held-out set is cut into sequences by a fixed shuffle: LIBERO-MAX into 4 sequences of 25 scenes, LIBERO-PRO into 4
of 40 and LIBERO-Plus into 7 of 40. Each sequence runs once from an empty start and once from the Meta Harness. The
general layer has five parts: the general harness with a section per task kind, the skill library, a runnable plan per
task kind (a Python module with the phases as functions and the scene's measurements as parameters), a world recipe (a
Python function from a scene description to a world) and lessons. Before handing over, the task's agent updates each part
without naming its own objects or positions. The layer is passed on only if every module imports, the plans run in the
task's world and the general harness stays under a size limit. Otherwise the previous layer is passed on. From the second
task on, plans and a recipe lower the stage-1 tool calls by 26\%, the output tokens by 25\% and the cost per task by 21\%
relative to a layer passed on as text only (\cref{tab:conteff}).

\begin{table}[h]
\centering
\caption{\textbf{Effort along the task sequences} (both starts pooled). The text-only layer passes on the general
harness, skills and lessons. \ourscont also passes runnable plans and a world recipe. Cost per task includes the live
stage. Lowest in \textbf{bold}.}
\label{tab:conteff}
\footnotesize\setlength{\tabcolsep}{2pt}
\begin{tabularx}{\linewidth}{lYYYY}
\toprule
& \multicolumn{2}{c}{Text-only layer} & \multicolumn{2}{c}{\ourscont} \\
\cmidrule(lr){2-3}\cmidrule(lr){4-5}
Per task & task 1 & later tasks & task 1 & later tasks \\
\midrule
Tool calls          & 40.1 & 38.5 & 32.3 & \textbf{28.5} \\
Output tokens (k)   & 33.4 & 28.9 & 31.3 & \textbf{21.8} \\
Stage-1 cost (\$)   & 1.46 & 1.46 & 1.27 & \textbf{1.07} \\
Cost per task (\$)  & 1.70 & 1.73 & 1.60 & \textbf{1.37} \\
\midrule
Tasks               & 30 & 1{,}047 & 30 & 1{,}042 \\
\bottomrule
\end{tabularx}
\end{table}

\section{Detailed results}
\label{app:results}

\begin{table}[h]
\centering
\caption{\textbf{Scene by scene,} $+$scenes won by the first method$/{-}$by the second, with Claude Opus 5.5 on the 640
held-out scenes. $^\ast$On the 540 scenes with paired Online runs (LIBERO-MAX: 100).}
\label{tab:pairs}
\footnotesize\setlength{\tabcolsep}{2pt}
\begin{tabularx}{\linewidth}{lYYY}
\toprule
& MAX & PRO & Plus \\
\midrule
\ours vs Direct            & +62/$-$6  & +28/$-$10 & +48/$-$17 \\
\oursmeta vs \ours         & +19/$-$7  & +14/$-$7  & +27/$-$21 \\
\oursmeta vs Direct        & +68/$-$0  & +33/$-$8  & +54/$-$17 \\
\ours vs Online$^\ast$     & +13/$-$5  & +32/$-$9  & +54/$-$19 \\
\oursmeta vs Online$^\ast$ & +16/$-$0  & +40/$-$10 & +58/$-$17 \\
\bottomrule
\end{tabularx}
\end{table}

\begin{table}[h]
\centering
\caption{\textbf{Success by perturbation} (\%) on held-out LIBERO-PRO and LIBERO-Plus with Claude Opus 5.5. $n$: scenes
per perturbation. Best in \textbf{bold}.}
\label{tab:breakdown}
\scriptsize\setlength{\tabcolsep}{2pt}
\begin{tabularx}{\linewidth}{lcYYY>{\columncolor{OursRow}}Y>{\columncolor{OursRow}}Y}
\toprule
Perturbation & $n$ & $\pi_{0.5}$ & Direct & Online & \ours & \oursmeta \\
\midrule
PRO swap        & 40 & 27.5 & 75.0 & 65.0 & 80.0 & \best{87.5} \\
PRO task        & 40 & 20.0 & 70.0 & 62.5 & \best{85.0} & \best{85.0} \\
PRO lan         & 40 & \best{97.5} & 67.5 & 72.5 & 80.0 & 90.0 \\
PRO object      & 40 & \best{87.5} & 57.5 & 57.5 & 70.0 & 70.0 \\
\midrule
Plus layout     & 40 & 77.5 & 62.5 & 60.0 & 77.5 & \best{80.0} \\
Plus camera     & 40 & 75.0 & 80.0 & 72.5 & 82.5 & \best{85.0} \\
Plus robot init & 40 & 80.0 & 67.5 & 72.5 & \best{82.5} & \best{82.5} \\
Plus language   & 40 & \best{90.0} & 77.5 & 65.0 & 85.0 & 80.0 \\
Plus light      & 40 & \best{95.0} & 72.5 & 70.0 & 85.0 & 90.0 \\
Plus background & 40 & \best{95.0} & 75.0 & 65.0 & 82.5 & 85.0 \\
Plus noise      & 40 & \best{82.5} & 55.0 & 75.0 & 72.5 & 80.0 \\
\bottomrule
\end{tabularx}
\end{table}

\paragraph{Benchmarks and perturbations.} \ours beats Direct on every benchmark (\cref{tab:pairs}) and on every
perturbation type (\cref{tab:breakdown}). $\pi_{0.5}$ is strongest where the scene stays LIBERO's own (reworded
instructions, changed appearance) and weakest when the layout or the task changes.

\paragraph{Second round.} Over the 1{,}578 held-out scenes of both rounds, Direct, \ours and \oursmeta reach 60.8, 79.5
and 82.4\%, with 67.5, 78.8 and 82.5\% on the 320 LIBERO-PRO scenes and 66.7, 81.0 and 84.3\% on the 559 LIBERO-Plus
scenes. The order is the same on each benchmark.

\paragraph{World fidelity.} We relate live success to the world's errors with a logistic regression that controls for
the benchmark, the method and the task family, over 1{,}916 Opus and 516 Astra episodes of \ours and \oursmeta. A tenfold
larger mean object error multiplies the odds of success by 0.34 for Opus and by 0.06 for Astra, and modeling the true
target multiplies them by 15 for Opus. These are associations, since cluttered scenes are also harder to model.

\section{Baselines}
\label{app:sh}
\paragraph{Show-Harness.} Show-Harness~\cite{chen2026show} controls a robot zero-shot with a VLM that picks one action
unit at a time (a 2 or 4\,cm move along one axis, grasp, release or done), with subtask planning and failure recovery. We
run its released runner, prompts and default zero-shot plugins with the same model as our agents. Only the robot side is
ours: its setpoints go through the same robot interface, and success is checked the same way. With the suite's step
budget it succeeds in 1 of 640 scenes. \cref{tab:main} reports its most favorable setting, up to 985 steps with its cap
of 200 action units, where 586 of the 640 episodes still use up the steps.

\paragraph{$\boldsymbol{\pi_{0.5}}$-LIBERO.} We use openpi's \texttt{pi05\_libero} checkpoint~\cite{black2025pi05},
fine-tuned on LIBERO's demonstrations of the base tasks behind all three benchmarks. It receives exactly the inputs of
openpi's LIBERO example (both views rotated by 180$^\circ$ and resized to 224 pixels, the 8-D state and the instruction),
executes 5 actions per inference call, and has the same step budget and success check.

\section{RoboDojo}
\label{app:dojo}
All agents are Claude Opus 5.5. The robot is RoboDojo's ARX X5 pair in Isaac Sim, with its 42 tasks. Online runs the
scene live for up to 40 minutes. \ours rehearses for up to 60 minutes in a MuJoCo copy that it builds from the first
frames, then runs the scene live with its harness for up to 40 minutes. Both stay within the task's step limit. \ifarxiv \cref{tab:dojo} reports the
first 285 episodes. \else The main
paper reports the 285 episodes finished at submission. \fi{}Here we compare, for every task, the first ten layouts that both
methods finished, 420 episodes per method (\cref{tab:dojosum}).

\begin{table}[h]
\centering
\caption{\textbf{RoboDojo, complete run} (42 tasks, ten layouts each).}
\label{tab:dojosum}
\footnotesize\setlength{\tabcolsep}{2pt}
\begin{tabularx}{\linewidth}{lYY}
\toprule
& Online & \ours \\
\midrule
Successes (of 420) & 111 & \best{147} \\
Success rate (\%) & 26.4 & \best{35.0} \\
Episodes won\,/\,lost against the other & 27\,/\,63 & \best{63\,/\,27} \\
Tasks better\,/\,worse (of 42) & 6\,/\,21 & \best{21\,/\,6} \\
Live stage (min per episode) & 8.4 & \best{6.3} \\
\bottomrule
\end{tabularx}
\end{table}

\ours succeeds in 147 episodes against 111 for Online and is better on 21 of the 42 tasks and worse on 6. The gains are
largest on tasks with several ordered steps: stacking blocks by language rises from 3 to 9 successes of 10, sorting
nesting dolls by size from 2 to 8, pouring balls into a vase from 0 to 5 and arranging the largest number from 5 to 8.
Over all 495 layouts that both methods finished, \ours succeeds in 173 against 129.

\section{Bimanual station}
\label{app:real}
The station has two 6-DoF arms and three RGB cameras, an overview camera and one on each wrist, with no depth. Its six
tasks are pressing buttons by number cards (press the button behind each card as many times as the card shows, then the
confirm button), covering and uncovering blocks with cups, plugging a charger into a power strip, packing four toys into a
box with a given orientation, hanging two mugs on a rack, and a three-piece Tower of Hanoi. Stage 1 builds the world from
input frames captured on the station before the live run, measuring positions by projecting pixels of the calibrated
views onto the table plane. The overview camera is calibrated once from the robot's own pose in its image, and the wrist
cameras follow from the arms' joint angles. The live stage runs with GPT-6 Astra at half speed.

\ours completed pressing buttons, covering and uncovering blocks, plugging in the charger and packing the toys
(\cref{fig:real,fig:physical}). To plug in the charger, the live agent first rotated the power strip, then used the left
wrist camera as a side view to align the plug. On the packing task, both baseline episodes ended after about two and a
half minutes, when the station stopped sending observations. By then Online had released the car beside the box and
moved the box, which the task forbids, and Direct had placed no toy in the box.

\begin{figure*}[t]
\centering
\includegraphics[width=\textwidth]{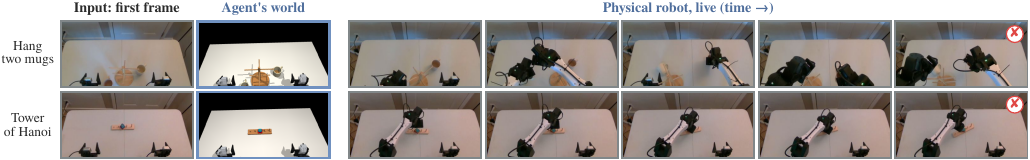}
\vspace{-1.5em}
\caption{\textbf{Failure cases on the bimanual station.} The two tasks that \ours has not completed, shown as in
\cref{fig:real}. The real mug rack is taller and lighter than in the agent's world, and the real Hanoi board sits closer
to the robot than estimated.}
\label{fig:realfail}
\end{figure*}

\paragraph{Failure cases.} Hanging two mugs and the Tower of Hanoi remain open (\cref{fig:realfail}). Both show the limits
of a world built from RGB frames without depth. The mug rack was taller than in the agent's world, with slanted pegs, and
so light that it was pushed away during the attempt. The Hanoi board sat closer to the robot than estimated and shifted
when a finger touched a neighboring peg. A first live step that re-measures heights with the wrist cameras, and world
tools that estimate mass from a light push, would address both.

\begin{figure*}[t]
\centering
\includegraphics[width=\textwidth]{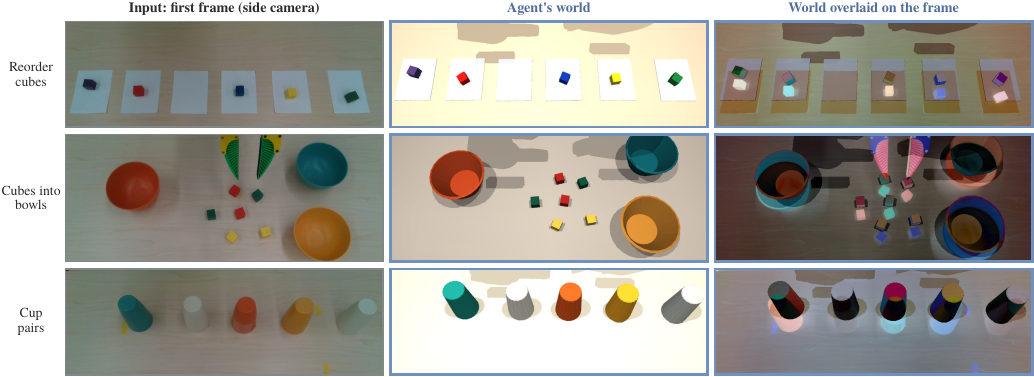}
\vspace{-1.5em}
\caption{\textbf{Worlds built for the Franka arm.} Per task: the side camera's first frame, the agent's world seen from
its estimated side camera, and both overlaid. Built from two RGB frames without depth and, for the first two tasks,
without a calibrated side camera.}
\label{fig:franka}
\end{figure*}

\section{Franka arm}
\label{app:franka}
\paragraph{Setup.} The robot is a Franka FR3 with a parallel gripper, a fixed side camera that looks down on the table and
a camera on the wrist, both RGB. Its interface moves the flange to a pose and opens or closes the gripper. Stage 1 receives
one frame of each camera, their intrinsics and the task in words, with no extrinsics, no hand-eye calibration and no
depth. In the perturbed copies of the world the side camera is moved by up to 6\,cm and 4$^\circ$, so the harness does not
trust the estimated camera pose and first calibrates the side camera from the gripper's position in its image
(\cref{fig:franka}).

\paragraph{Tasks.} \emph{Reorder cubes}: six paper cells stand in a row, five hold cubes and one is empty. Seen from the
side camera the cubes read purple, red, (empty), blue, yellow, green, and they must be rearranged to read red, yellow,
green, blue, purple, with the empty cell as the only buffer. A move picks one cube and puts it on an empty cell, at least
four moves are needed, and every cube must end upright inside its cell. \emph{Cubes into bowls}: two red, two yellow and
two dark green cubes go into the orange-red, orange-yellow and teal bowls, without moving the bowls. Both tasks end with
the gripper open and the arm back at its start posture.

\paragraph{Stage 1.} Stage 1 runs once per task, and its harness serves all five trials of that task. For each task, 12
rehearsal agents (Claude Opus 5.5 and GPT-6 Astra) each build a world and write a harness, and 6 more start from the best
of these. Each harness is then tested in the worlds that the other agents built from the same frames, and the one that
succeeds most often is handed over: in all 17 other worlds for the cube order and in 8 of 17 for the cube bowls. Both
chosen harnesses were written by Claude Opus 5.5, and no real trial was used to choose them.

\paragraph{Protocol.} All three methods run with Claude Opus 5.5, in rounds of one trial per method. An operator resets
the scene before each trial and judges success. Every failure counts, including aborted trials, and only an
interruption unrelated to the method and before the first robot command may be rerun. The cube order starts from the
same layout in every trial. In the cube bowls the bowls stay in place and the cubes are placed at random. Online has the
same time limit as the live stage of \ours. Direct writes its program from the same inputs without the robot, then runs
it once. \cref{tab:franka} gives the time and effort per trial.

\begin{figure}[h]
\centering
\includegraphics[width=\linewidth]{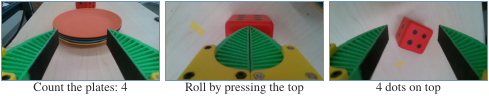}
\vspace{-1.6em}
\caption{\textbf{\ours on dice and plates} (wrist camera). As its harness prescribes, the live agent counts the plates
from two sides before it rolls the die by pressing its top face.}
\label{fig:dice}
\end{figure}

\paragraph{More tasks.} Five more tasks follow the same protocol, with the objects or the hidden colors placed anew
in every trial. \emph{Cup pairs}: five upside-down cups each hide one block, two pairs of blocks share a color and the
fifth has a third color. The robot lifts one cup at a time, may leave two cups open only if their blocks match, and stops
at the first matching pair, with the fewest expected lifts. \emph{Dice and plates}: count the plates in one or more nested
stacks and roll a foam die that is too wide to grasp until that many dots are on top. \emph{Pen slots}: put each loose pen
into an empty slot of a holder and push it in. \emph{Stack tableware}: nest all bowls into one stack and all cups into
another. \emph{Fruit basket}: move the fruits from a basket of mixed produce into an empty basket and leave the
vegetables in the first one. For these tasks the measured side camera pose is an input of all methods, and stage 1 uses
6 rehearsal agents and 6 more that start from the best. \ours succeeds in 24 of the 25 trials, against 13 for Online and
1 for Direct (\cref{tab:franka}). In its world the rehearsal agent for the cup pairs worked out the lifting order with the
fewest expected lifts and wrote into the harness what to do after each lift. The one for the dice found that pushing the
die only slid it, while pressing on its top face rolled it (\cref{fig:dice}). In one Online trial of the cup pairs two
cups tipped over and left a red and a blue block uncovered. One \ours trial of the tableware ran with GPT-6 Astra as the
live agent. For the last four tasks Direct wrote one program for all five trials.

\begin{table}[h]
\centering
\caption{\textbf{Franka arm,} successes in five trials per task, and mean wall-clock minutes and input tokens of the
live agent per trial, for Direct (D), Online (O) and \ours (\oursinitial). Stage 1 is not included.}
\label{tab:franka}
\footnotesize\setlength{\tabcolsep}{3pt}
\begin{tabular*}{\linewidth}{@{\extracolsep{\fill}}lccccccc@{}}
\toprule
 & \multicolumn{3}{c}{Successes\,$\uparrow$} & \multicolumn{2}{c}{Minutes} & \multicolumn{2}{c}{In (M)} \\
\cmidrule(lr){2-4}\cmidrule(lr){5-6}\cmidrule(lr){7-8}
Task & D & O & \cellcolor{OursRow}\oursinitial & O & \cellcolor{OursRow}\oursinitial & O & \cellcolor{OursRow}\oursinitial \\
\midrule
Reorder cubes & 0 & 3 & \cellcolor{OursRow}\best{5} & 8.2 & \cellcolor{OursRow}4.4 & 2.91 & \cellcolor{OursRow}1.04 \\
Cubes into bowls & 0 & 2 & \cellcolor{OursRow}\best{5} & 8.7 & \cellcolor{OursRow}8.3 & 1.72 & \cellcolor{OursRow}2.65 \\
Cup pairs & 1 & 2 & \cellcolor{OursRow}\best{5} & 8.0 & \cellcolor{OursRow}4.2 & 1.86 & \cellcolor{OursRow}1.28 \\
Dice and plates & 0 & 0 & \cellcolor{OursRow}\best{5} & 13.2 & \cellcolor{OursRow}4.6 & 4.06 & \cellcolor{OursRow}1.44 \\
Pen slots & 0 & \best{5} & \cellcolor{OursRow}\best{5} & 8.5 & \cellcolor{OursRow}6.7 & 2.68 & \cellcolor{OursRow}1.63 \\
Stack tableware & 0 & 3 & \cellcolor{OursRow}\best{5} & 10.5 & \cellcolor{OursRow}9.5 & 3.27 & \cellcolor{OursRow}2.19 \\
Fruit basket & 0 & 3 & \cellcolor{OursRow}\best{4} & 13.0 & \cellcolor{OursRow}20.8 & 4.74 & \cellcolor{OursRow}2.42 \\
\midrule
All (of 35) & 1 & 18 & \cellcolor{OursRow}\best{34} & & \cellcolor{OursRow} & & \cellcolor{OursRow} \\
\bottomrule
\end{tabular*}
\end{table}

\end{document}